\documentclass[letterpaper]{article} 
\usepackage{aaai2027}  
\usepackage[hyphens]{url}  
\usepackage{graphicx} 
\usepackage{booktabs}
\usepackage{siunitx}
\usepackage{multirow}
\usepackage{tabularx}
\usepackage{mathtools}
\usepackage{array}
\usepackage{pifont}
\usepackage{amsmath}
\usepackage{placeins}
\providecommand{\cmark}{\ding{51}}
\providecommand{\xmark}{\ding{55}}
\usepackage{natbib}  
\usepackage{caption} 
\title{DisasterSAGE: Evidence-to-Action Learning for Disaster Response from Remote Sensing}
\author{
    Yuhang Yan\equalcontrib,
    Xuning Tan\equalcontrib,
    Junsheng Yao,
    Bokang Yang,
    Qingyu Li\corresponding
}
\affiliations{
    School of Science and Engineering, The Chinese University of Hong Kong (Shenzhen),\\
    Longgang, Shenzhen, Guangdong, 518172, P.R. China\\
    liqingyu@cuhk.edu.cn
}

\begin{document}

\maketitle

\begin{abstract}
Vision--language models (VLMs) have shown promising capabilities in
understanding remote sensing imagery, but disaster response requires more
than visual recognition or question answering. Turning complete visual
evidence into verifiable, rule-constrained decisions remains difficult
because current supervision rarely records how evidence is grounded,
computed, and converted into actions. To address this gap, we introduce
\textbf{DisasterSAGE}, an Evidence-to-Action (E2A) framework for disaster
reasoning. \textbf{DisasterSAGE-Agent} first constructs verified E2A
traces by integrating mask-complete evidence, documented professional
knowledge, and deterministic execution. From these traces, we build
\textbf{DisasterSAGE-Bench}, which provides 75,843 image-conditioned
tasks from 42 real-world events and 13 terrestrial and marine disaster
types, with 245 executable templates spanning 5 levels from area and
count to optimization and cost. The benchmark requires models to preserve
visual grounding while performing rule-based numerical, spatial, graph,
and optimization operations. We therefore develop \textbf{DisasterSAGE-7B},
a 7B vision--code model initialized through task-vector merging and
aligned with E2A supervised fine-tuning, Grounding reinforcement learning,
and Action reinforcement learning. Experiments reveal substantial
limitations of open-source VLMs on higher-level E2A tasks. On the fixed
test split, DisasterSAGE-7B improves the five-level macro score from 10.79
to 66.41 and the disaster-type macro score from 19.61 to 67.80.
\end{abstract}

\begin{links}
    \link{Code}{https://github.com/Ireliya/DisasterSAGE}
\end{links}

\section{Introduction}

Rapidly assessing damaged targets, infrastructure conditions, and potential risks is fundamental to rescue resource allocation and recovery planning. Remote sensing imagery provides broad-area, timely, and repeatable disaster observations~\cite{satellite}, while vision--language models (VLMs) make these observations queryable and interpretable in natural language. Recent remote sensing VLMs support instruction following in RSGPT~\cite{rsgpt}, multisensor image comprehension in EarthGPT~\cite{earthgpt}, and grounded dialogue in GeoChat~\cite{geochat}. Yet response planning often requires literature-grounded operational assessments: which structures fall within a wildfire exposure-distance threshold~\cite{nicoletta2023firelossrate}, how wildfire exposure changes road-network connectivity~\cite{arango2023dynamic}, how road-network recovery time varies with damage level and available recovery resources~\cite{arango2025recovery}, and how debris clearance and equipment repositioning can restore supply--demand connectivity cost-effectively~\cite{sayarshad2020dynamic}. These assessments require task-relevant visual evidence to be recovered, converted into computable states, and evaluated with source-grounded spatial, graph, temporal, and optimization rules.
\begin{table*}[t]
\centering

\small
\setlength{\tabcolsep}{1.65pt}
\renewcommand{\arraystretch}{0.95}

\begin{tabular}{@{}l|cc|cc|cccccc|rrr@{}}
\toprule
\multirow{2}{*}{\textbf{Dataset}}
& \multicolumn{2}{c|}{\textbf{Data Modality}}
& \multicolumn{2}{c|}{\textbf{Scope}}
& \multicolumn{6}{c|}{\textbf{Annotation and Tasks}}
& \multicolumn{3}{c}{\textbf{Scale}} \\

\cmidrule(lr){2-3}
\cmidrule(lr){4-5}
\cmidrule(lr){6-11}
\cmidrule(lr){12-14}

& \textbf{Opt.}
& \textbf{SAR}
& \textbf{MH}
& \textbf{Mar.}
& \textbf{Perc.}
& \textbf{Text}
& \textbf{Grd.}
& \textbf{Quant.}
& \shortstack{\textbf{Spatial}\\[-1pt]\textbf{Reason.}}
& \textbf{Traj.}
& \textbf{Haz.}
& \textbf{Events}
& \shortstack{\textbf{Text}\\[-1pt]\textbf{Pairs}} \\
\midrule

xBD
& \cmark & \xmark & \cmark & \xmark
& \cmark & \xmark & \xmark & \xmark & \xmark & \xmark
& 6 & 19 & -- \\

Sen1Floods11
& \cmark & \cmark & \xmark & \xmark
& \cmark & \xmark & \xmark & \xmark & \xmark & \xmark
& 1 & 11 & -- \\

Incidents1M$^{*}$
& \cmark & \xmark & \cmark & \xmark
& \cmark & \xmark & \xmark & \xmark & \xmark & \xmark
& 43$^{\dagger}$ & -- & -- \\

FloodNet
& \cmark & \xmark & \xmark & \xmark
& \cmark & \cmark & \xmark & \cmark & \xmark & \xmark
& 1 & 1 & 11K \\

SpaceNet~8
& \cmark & \xmark & \xmark & \xmark
& \cmark & \xmark & \xmark & \xmark & \cmark & \xmark
& 1 & 2 & -- \\

RescueNet
& \cmark & \xmark & \xmark & \xmark
& \cmark & \xmark & \xmark & \xmark & \xmark & \xmark
& 1 & 1 & -- \\

MADOS$^{\S}$
& \cmark & \xmark & \xmark & \cmark
& \cmark & \xmark & \xmark & \xmark & \xmark & \xmark
& 2$^{\ddagger}$ & -- & -- \\

BRIGHT
& \cmark & \cmark & \cmark & \xmark
& \cmark & \xmark & \xmark & \xmark & \xmark & \xmark
& 7 & 14 & -- \\

LADI v2
& \cmark & \xmark & \cmark & \xmark
& \cmark & \xmark & \xmark & \xmark & \xmark & \xmark
& -- & $>$50 & -- \\

DisasterM3
& \cmark & \cmark & \cmark & \xmark
& \cmark & \cmark & \cmark & \cmark & \cmark & \xmark
& 10 & 36 & 123K \\

DisasterVQA$^{*}$
& \cmark & \xmark & \cmark & \xmark
& \xmark & \cmark & \xmark & \cmark & \xmark & \xmark
& -- & -- & 4.4K \\

\midrule

\textbf{DisasterSAGE-Bench}
& \cmark & \cmark & \cmark & \cmark
& \cmark & \cmark & \cmark & \cmark & \cmark & \cmark
& \textbf{13} & \textbf{42} & \textbf{75.8K} \\

\bottomrule
\end{tabular}

\parbox{\textwidth}{\footnotesize
$^{\dagger}$ Incident labels rather than disaster types.
$^{\ddagger}$ Primary pollution targets (marine debris and oil spill),
alongside 15 semantic classes. $^{\S}$ 174 Sentinel-2 scenes rather than distinct disaster events.
$^{*}$ Ground-level social-media imagery, not remote sensing imagery.
}

\caption{
Comparison of representative visual disaster datasets by data modality,
scope, supervision, task coverage, and scale.
}
\label{tab:dataset_comparison}

\parbox{\textwidth}{\footnotesize
\textit{Abbreviations:}
Opt., optical or RGB imagery; SAR, synthetic aperture radar imagery;
MH, multi-hazard scope; Mar., marine coverage;
Perc., perception labels; Text, textual or language annotations;
Grd., language-conditioned grounding; Quant., numerical tasks;
Spatial Reason., relational or network reasoning;
Traj., structured trajectories; Haz., number of disaster types.
Events and Text Pairs denote distinct historical disaster events and
image-conditioned prompt--target pairs, respectively.
\cmark~and \xmark~indicate supported and unsupported attributes.
}

\end{table*}

\begin{figure}[!t]
\centering
\includegraphics[width=\columnwidth]{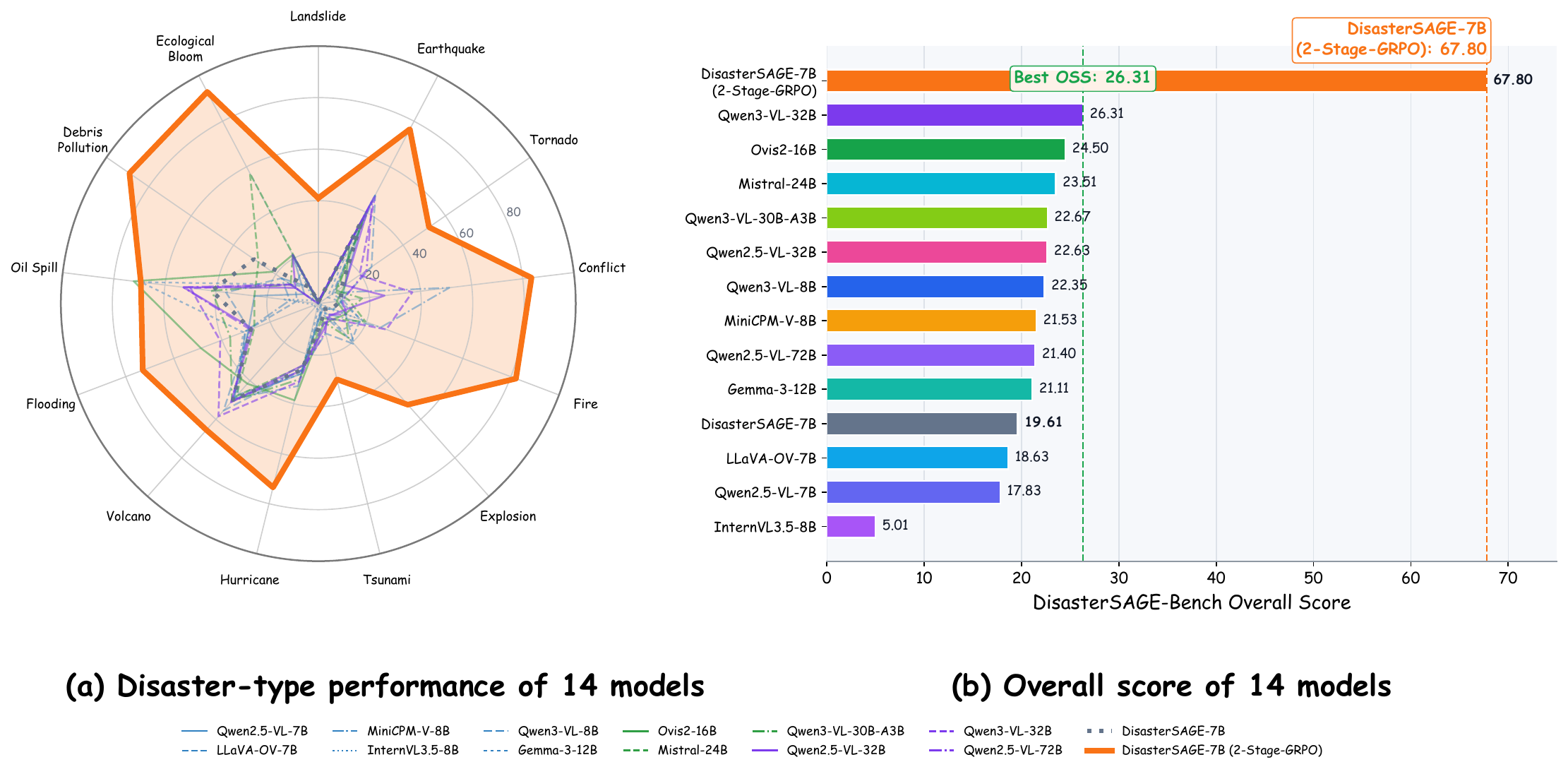}
\caption{
DisasterSAGE-Bench result preview: (a) disaster-type macro scores and
(b) overall ranking of representative open VLMs and staged
DisasterSAGE-7B checkpoints, including the final two-stage GRPO model.
}
\label{fig:table1_overview}
\end{figure}

Learning this evidence-to-action process requires supervision of
intermediate states and rule-governed operations, yet existing datasets
cover only parts of it: xBD~\cite{xbd} covers building damage,
FloodNet~\cite{floodnet} supports post-flood understanding and question
answering, and DisasterM3~\cite{disasterm3} provides image--language
supervision across hazards, sensors, and tasks. Most datasets in
Table~\ref{tab:dataset_comparison} supervise endpoints---labels, masks,
questions, or final text---rather than an explicit executable transition
from evidence to rule-evaluated states.
This endpoint-centered supervision limits the auditability of answer generation.
A correct answer may still be produced from incomplete evidence or
incorrect evidence--variable binding, while an incorrect answer provides
little indication of whether the failure arises from grounding, state
construction, calculation, spatial reasoning, or action mapping.

This ambiguity is especially problematic for disaster assessment, where
actionable outputs require a complete path from evidence to response:
evidence must be grounded, bound to scene states, evaluated with
documented rules, and converted into reproducible actions. We define this
path as the \emph{Evidence-to-Action (E2A) trace}, comprising evidence,
observation, state, knowledge, impact, and action. Existing
evidence-seeking methods address only part of this requirement.
GeoReason~\cite{georeason} aligns reasoning traces with final decisions,
and RS-EoT~\cite{Socrates} supports evidence-grounded reasoning through
iterative visual evidence seeking. However, these methods do not provide
complete E2A traces as scalable supervision.

To provide such supervision, we propose DisasterSAGE-Agent, an offline
trace-generation agent that integrates remote sensing imagery, complete
object masks, executable task templates, professional references, and
deterministic program outputs into six-field E2A traces. After generation,
automatic verification checks visual-evidence completeness, object counts,
coordinates, finite values, units, schema validity, and consistency under
re-execution. Only traces that pass these checks are retained as auditable
process-level supervision.

Based on the verified traces, we establish DisasterSAGE-Bench with
75{,}843 image-conditioned tasks generated from 245 executable templates. These tasks cover
42 real-world events and 13 terrestrial and marine disaster types. The
templates define 5 levels of operational complexity: L1 area and
count, L2 compactness and shape, L3 proximity and buffer, L4 graph and
connectivity, and L5 optimization and cost. Rather than assigning only
an endpoint label, each instance pairs complete visual evidence with a
verified trajectory and a deterministic target, enabling both
final-answer evaluation and diagnosis of grounding or action-execution
errors. The targets are reproducible under encoded rules, rather than
intended as universal decisions for field response. Thus each instance
supervises the path to an answer, not merely the answer itself. 

DisasterSAGE-Bench couples remote sensing grounding with numerical,
spatial, graph, and optimization reasoning. Its executable templates
require models to bind visual evidence to variables, manipulate formulas,
track intermediate states, and execute structured operations. These
requirements make code-model priors particularly suitable for higher-level
E2A tasks. Therefore, we develop DisasterSAGE-7B, a 7B vision--code model
initialized through compatible task-vector merging. Its training-free
initialization preserves the full visual pathway while injecting
code-model priors into the shared language backbone, enabling a single
image-conditioned model to combine visual grounding with latent
programmatic reasoning without an external code engine at inference.
E2A supervised fine-tuning (E2A SFT) establishes the trace protocol,
Grounding reinforcement learning (Grounding RL) improves complete
evidence recovery, and Action reinforcement learning (Action RL) aligns
rule-constrained outputs with answer semantics and format.
Figure~\ref{fig:table1_overview} previews the resulting empirical gap:
representative open VLMs remain far below staged DisasterSAGE-7B
checkpoints on the fixed test split, especially at higher E2A levels.

Our contributions are threefold:
\begin{itemize}
    \item We introduce DisasterSAGE-Agent to generate verified E2A traces from complete evidence, professional sources, and deterministic execution.
    \item We build DisasterSAGE-Bench with 75{,}843 tasks from 42 events, 13 disaster types, and 245 templates across five reasoning levels.
    \item We develop DisasterSAGE-7B, a 7B image-conditioned vision--code model that couples compatible task-vector initialization with E2A SFT, Grounding RL, and Action RL for verifiable evidence-to-action reasoning.
\end{itemize}
\section{Related Work}
\paragraph{Remote sensing vision--language reasoning.}
Existing research covers visual question answering with
RSVQA~\cite{rsvqa} and EarthVQA~\cite{earthvqa}; contrastive
image--text pretraining with RemoteCLIP~\cite{remoteclip} and
RS5M/GeoRSCLIP~\cite{GeoRSCLIP}; instruction-following models such as
RSGPT~\cite{rsgpt}, EarthGPT~\cite{earthgpt}, and
GeoChat~\cite{geochat}; and the multitask benchmark
VRSBench~\cite{vrsbench}. A recent survey~\cite{vision} provides a
broader overview of the field. These works make remote sensing imagery
more accessible through question answering, retrieval, captioning, and
dialogue, but their supervision is usually attached to answers or
language responses rather than to executable intermediate states. Beyond
perception-oriented tasks, GeoReason~\cite{georeason} improves
consistency between reasoning traces and final decisions, while
RS-EoT~\cite{Socrates} promotes evidence-grounded reasoning through
iterative visual evidence seeking. RescueADI~\cite{liu2025rescueadi}
further plans and executes tools for perception, counting, area
calculation, and path finding. Nevertheless, these methods do not
explicitly connect visual evidence to documented disaster variables and
executable decision rules.

\paragraph{Remote Sensing Datasets for Disaster Vision Tasks.}
Visual disaster datasets mainly supervise perception or language endpoints.
xBD~\cite{xbd}, BRIGHT~\cite{bright}, and LADI v2~\cite{scheele2025ladiv2}
cover damage; Sen1Floods11~\cite{sen1floods11}, FloodNet~\cite{floodnet},
SpaceNet~8~\cite{spacenet}, and RescueNet~\cite{rescuenet} cover water,
roads, buildings, or UAV scenes. Incidents1M~\cite{weber2022incidents1m}
and DisasterVQA~\cite{almohannadi2026disastervqa} use social-media imagery
for recognition and VQA; MADOS~\cite{mados} segments marine pollutants, and
DisasterM3~\cite{disasterm3} provides multi-hazard remote sensing
image--language supervision. DisasterInsight~\cite{tehrani2026disasterinsight}
evaluates building function, damage, counting, and grounded reports.
However, these datasets do not expose a complete executable trace from
evidence and domain knowledge to rule-evaluated states and responses.

\paragraph{Model merging and programmatic reasoning.}
Model merging combines compatible models in parameter space to integrate
complementary capabilities without training a new model from scratch.
In multimodal settings, it can transfer capabilities such as coding
while preserving the visual pathway. Model soups~\cite{model} and
TIES-Merging~\cite{ties} use parameter averaging and interference
reduction, while VisCodex~\cite{viscodex} and REMEDY~\cite{remedy}
extend merging to multimodal models. Program-of-thought
prompting~\cite{program} and PAL~\cite{pal} instead execute generated
programs with an external interpreter. However, these methods do not
jointly preserve fine-grained disaster evidence and align it with
formula, spatial, graph, and optimization operations in a single
image-conditioned model.

\section{DisasterSAGE}
\label{sec:disastersage}

We propose DisasterSAGE-Agent for verified E2A trace generation and
use the resulting traces to construct DisasterSAGE-Bench. This section
first describes how the agent combines annotations, disaster references,
and deterministic execution, and then explains how the traces form
benchmark instances across events and hazards.

\subsection{DisasterSAGE-Agent}
\label{sec:disastersage_agent}
Each task is generated from an executable template $\tau$ with four
components: required object classes $\mathcal{C}$, ground sample
distance $g$, deterministic operation $F$, and target serializer $H$.
We write this template as $\tau=(\mathcal{C},g,F,H)$. The required-class
masks $M_{\mathcal{C}}$ and the mask-to-box operator $\mathcal{B}$ then produce
mask-complete evidence $E_{\tau}$, executed state $v_{\tau}$, and target
$y_{\tau}$:
\begin{equation}
\begin{aligned}
E_{\tau} &= \mathcal{B}(M_{\mathcal{C}}),\\
v_{\tau} &= F(M_{\mathcal{C}};g),\\
y_{\tau} &= H(v_{\tau}).
\end{aligned}
\label{eq:e2a_execution}
\end{equation}
Eq.~\eqref{eq:e2a_execution} links evidence, state, and target under
literature-specified variables, thresholds, operators, quantities, and
costs. Each verified trace is a six-field record
$z=(e,o,s,k,i,a)$: evidence $e$; observation $o$; state $s$;
knowledge $k$; impact $i$; action $a$. The trace state $s$ serializes
the executed state $v_{\tau}$. Four model-backed roles process the trace
sequentially.

\textbf{Evidence--Observer} records required objects and image-supported
observations from the image, query, and mask-derived object set
(Qwen2.5-VL-72B-Instruct~\cite{qwen2}). \textbf{State--Knowledge}
binds objects to template variables and executed values, then records
the retrieved formula, threshold, or rule
(DeepSeek-R1-Distill-Llama-70B~\cite{deepseek}). \textbf{Impact--Action}
expresses the verified state's operational meaning and rule-constrained
procedure (Llama-3.3-70B-Instruct~\cite{llama3}). \textbf{Trace Verifier}
reviews the trace against the task specification, reference material,
and deterministic target (Skywork-Critic-Llama-3.1-70B~\cite{skyworkcritic2024}).
Each field pair is passed to the next role.

These models organize authoritative inputs rather than determine task
truth. Acceptance requires deterministic checks of evidence completeness,
coordinates, template variables, finite values, units, schema closure,
and agreement with re-execution. Failed instances are regenerated or
removed, yielding auditable supervision for encoded procedures rather
than unconstrained rationales.

\begin{figure*}[!t]
    \centering
    \includegraphics[
        width=0.88\textwidth
    ]{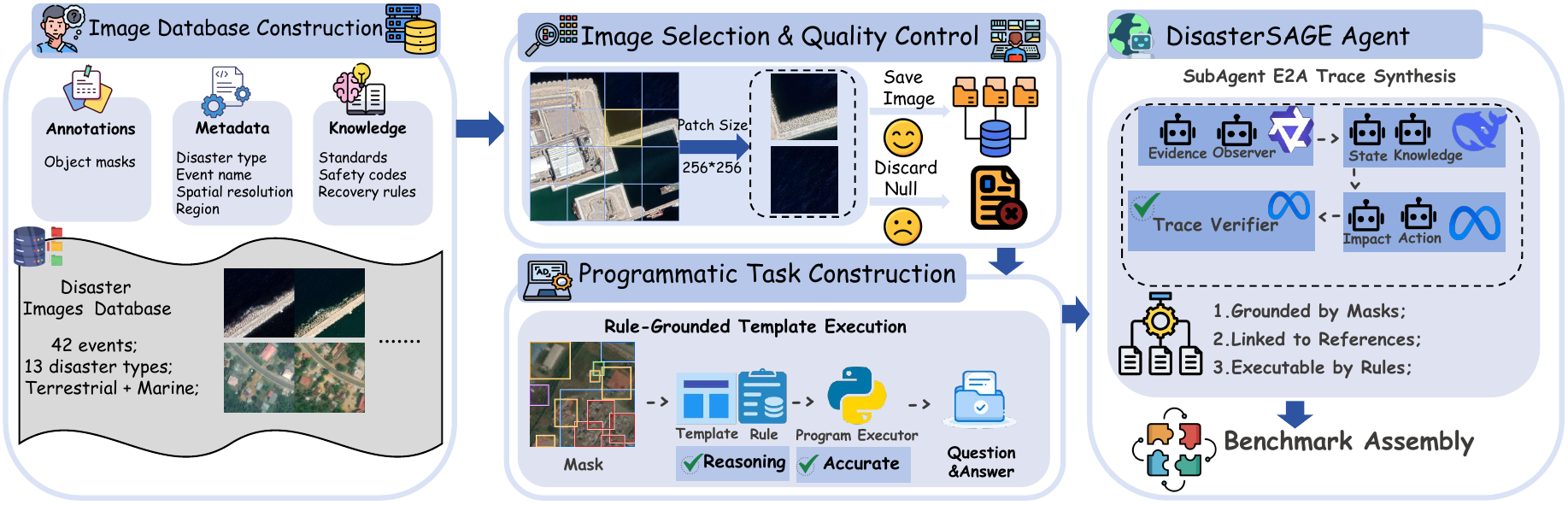}
    \caption{Construction of DisasterSAGE-Bench with DisasterSAGE-Agent,
    covering image database assembly, quality control, programmatic task
    generation, and verified E2A trace synthesis.}
    \label{fig:dataset_construction}
\end{figure*}

\subsection{DisasterSAGE-Bench}
\label{sec:disastersage_bench}
We construct the image database from DisasterM3
and MADOS. Using DisasterSAGE-Agent to generate verified
E2A traces, we build DisasterSAGE-Bench as a multi-hazard executable
benchmark (Figure~\ref{fig:dataset_construction}). As summarized in
Table~\ref{tab:disastersage_statistics}, DisasterSAGE-Bench contains
75{,}843 image-conditioned instances from 42 real events across five
continents and 13 terrestrial and marine hazards. Each stores the image,
question, complete evidence, trace, and target; states and targets follow
documented rules, making the benchmark re-executable rather than a
collection of field-response decisions.
Four disaster-response professionals collectively reviewed all operational
rules used in the final benchmark.

\begin{figure*}[t]
    \centering
    \includegraphics[
        width=0.83\textwidth
    ]{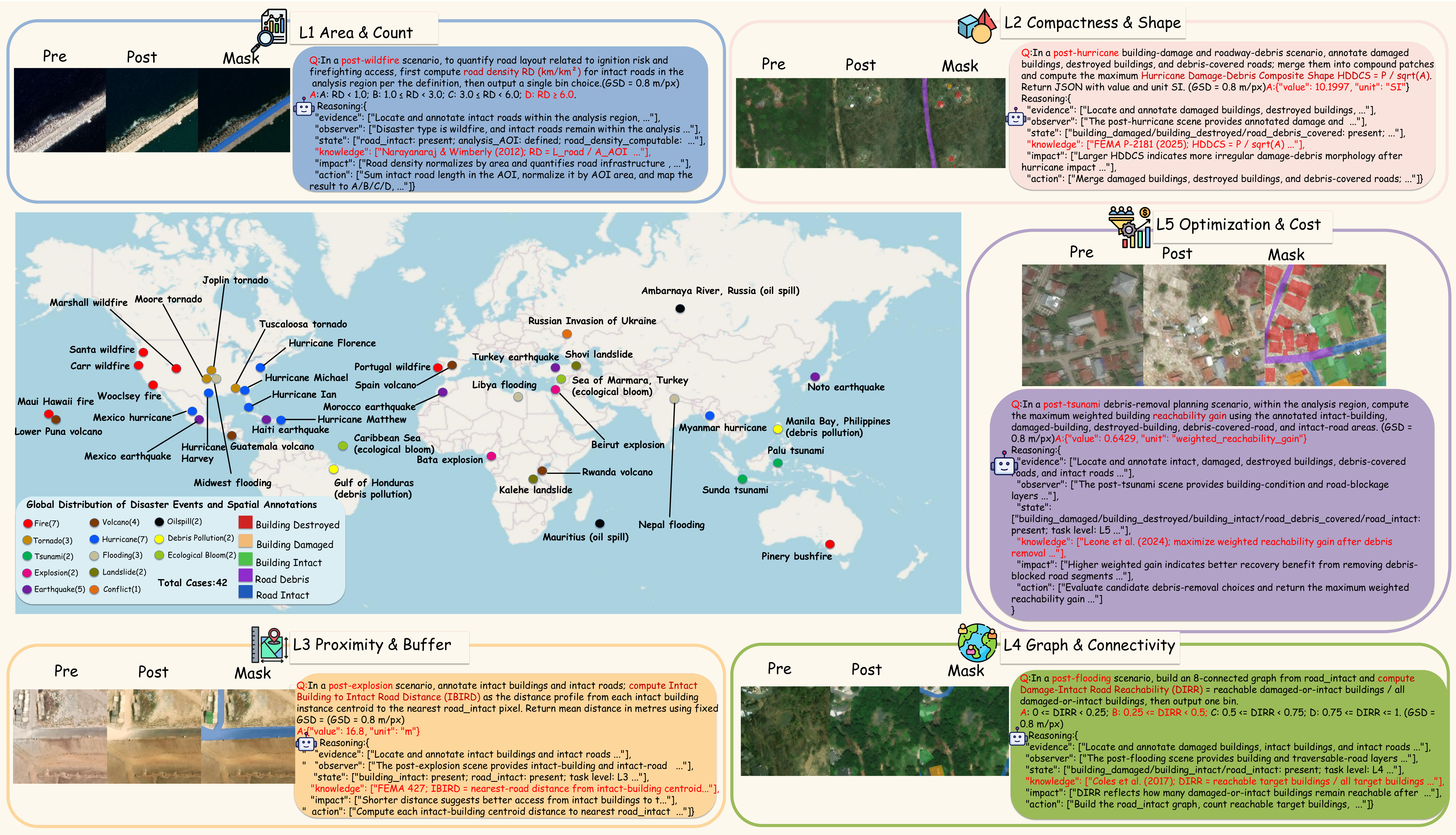}

    \caption{Representative E2A samples from mask-complete evidence to
    categorical, binary, and quantitative targets across five levels.}
    \label{fig:e2a_samples}
\end{figure*}

Its 245 templates form five E2A levels
(Figure~\ref{fig:e2a_samples}): L1 area/count, L2 compactness/shape,
L3 proximity/buffer, L4 graph/connectivity, and L5 optimization/cost.
Categorical targets retain identifier and semantic interval, binary
targets explicit meaning, and quantitative targets value and unit.
Terrestrial and marine scenes use 0.8 and 10 m per pixel, respectively.
Complete masks yield 457{,}339 boxes.The fixed split contains 60{,}669 training, 7{,}587 validation, and 7{,}587 test instances. All stages use the same split, enabling
consistent comparison across model checkpoints.

\paragraph{Raster graph execution.}
Road masks are thinned to one-pixel centerlines and converted into an eight-neighbor graph; building centroids snap to the nearest centerline, and the largest component defines the serviceable core. Obstruction-aware tasks remove affected pixels and invalid diagonal transitions. Routing weights orthogonal and diagonal steps by $g$ and $\sqrt{2}g$ and applies multi-source Dijkstra with template-specific costs. Empty graphs and invalid denominators are rejected. These operators generate targets only; masks and graphs remain hidden at evaluation.

\begin{table}[t]
\centering

\small
\setlength{\tabcolsep}{3.5pt}
\renewcommand{\arraystretch}{1.08}

\begin{tabularx}{\columnwidth}{
    @{}
    >{\raggedright\arraybackslash}X
    r
    @{}
}
\toprule
\textbf{Statistic} & \textbf{Value} \\
\midrule

\multicolumn{2}{@{}l@{}}{\textbf{Task diversity}} \\

Task/action templates
& 245 \\

Disaster events / represented continents
& 42 / 5 \\

Spatial-resolution regimes
& 0.8--10 m per pixel \\

\midrule

\multicolumn{2}{@{}l@{}}{\textbf{E2A trace supervision}} \\

Average reasoning question length
& 274.84 \\

Average reasoning process length
& 1,234.28 \\

Maximum reasoning question length
& 548 \\

Maximum reasoning process length
& 2,631 \\

\midrule

\multicolumn{2}{@{}l@{}}{\textbf{Evaluation protocol}} \\

Train / validation / test
& \mbox{60,669 / 7,587 / 7,587} \\

\bottomrule
\end{tabularx}
\caption{
DisasterSAGE-Bench construction statistics.
The reasoning process is the concatenated E2A trace from evidence
to action, excluding the final answer. Lengths are computed from raw
serialized strings before tokenization.
}
\label{tab:disastersage_statistics}
\end{table}

\section{DisasterSAGE-7B}
\label{sec:disaster_codex}
DisasterSAGE-Bench contains image-conditioned tasks coupling remote
sensing grounding with numerical, spatial, graph, and optimization
operations. They require evidence recovery and code-like reasoning over
formulas, variables, graphs, and programs. We construct a 7B
DisasterSAGE-7B by transferring a code-task direction into a VLM-compatible
language backbone while retaining visual modules.

For training-free initialization, we merge architecture-compatible
language parameters around a shared base $\theta_b$ while preserving the
VLM visual pathway. The vision--language checkpoint $\theta_v$ and
code-language checkpoint $\theta_c$ define task directions weighted by
$\lambda$. Using established weight-space composition~\cite{model} under
vision--code compatibility constraints~\cite{viscodex}, the directions
$\Delta_v,\Delta_c$ and DisasterSAGE-7B initialization
$\theta_{\mathrm{DC}}$ are
\begin{equation}
\begin{gathered}
\Delta_v \coloneqq \theta_v - \theta_b,
\quad
\Delta_c \coloneqq \theta_c - \theta_b, \\[-1pt]
\theta_{\mathrm{DC}}
= \theta_b
+ \lambda\,\Delta_v
+ (1-\lambda)\,\Delta_c .
\end{gathered}
\label{eq:merge}
\end{equation}
Eq.~\eqref{eq:merge} merges only language parameters and retains all VLM
visual modules. This training-free initialization requires no external
code engine; disaster-specific E2A capability is learned from verified traces through E2A
supervised fine-tuning, Grounding reinforcement learning, and Action
reinforcement learning. The checkpoints and $\lambda$ are specified in
the experimental setup.

\subsection{E2A SFT: Structured-Trace Cold Start}
\label{sec:e2a_sft}
Task-vector merging provides complementary priors; E2A fine-tuning turns them into links among disaster objects, computational states, documented rules, and outputs. We fine-tune DisasterSAGE-7B on the verified traces produced by DisasterSAGE-Agent. Given an image and task question, the model generates the six E2A fields followed by the deterministic target, serialized as one reasoning block and one answer block.

This stage establishes the output protocol and initializes a policy that can bind visible objects to subsequent variables and operations. The resulting imitation-based cold start is then strengthened by two reward-driven stages that directly optimize evidence-set completeness and task-specific numerical tolerance.

\subsection{Progressive E2A Reinforcement Learning}
\label{sec:progressive_e2a_rl}

\begin{figure*}[!t]
    \centering
    \includegraphics[
        width=0.91\textwidth
    ]{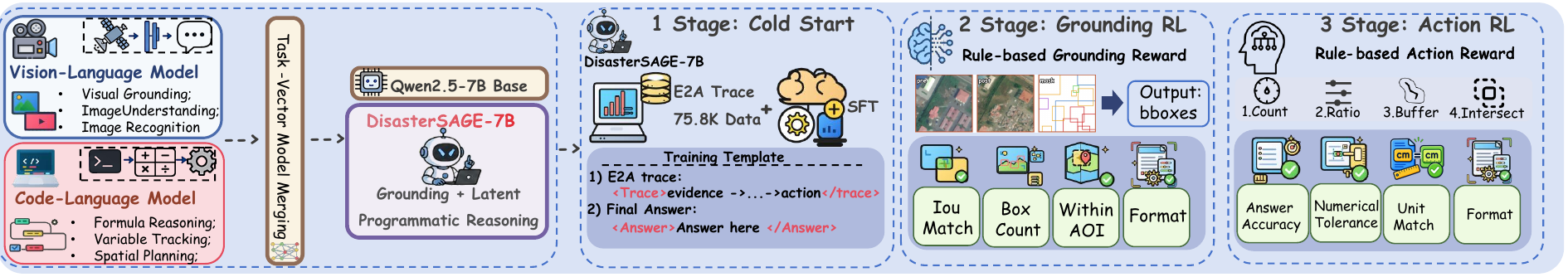}
    \caption{Three-stage DisasterSAGE-7B training: task-vector
    initialization, E2A SFT, Grounding RL, and Action RL with rule-based
    rewards across five reasoning levels.}
    \label{fig:training_framework}
\end{figure*}

After the initialization and E2A SFT stages in
Figure~\ref{fig:training_framework}, we use Group Relative Policy
Optimization (GRPO)~\cite{deepseekmath}: Grounding RL optimizes
task-relevant evidence selection, and Action RL further optimizes
rule-constrained decision generation. This ordering follows the dependency
structure of E2A reasoning. Area, buffer, graph, and optimization
operators operate on recovered objects; therefore, missing or duplicated
evidence alters the state representation used for action reward
evaluation.

\subsubsection{Stage 1: Grounding RL}
Trace decomposition yields 119{,}134 localization instances. The
predicted box set $P$ is matched to the non-empty reference box set $G$.
Greedy matching by intersection over union (IoU) returns $\pi^\ast$, a
set of matched pairs $(p,q)$ with $p\in P$ and $q\in G$. The format score
$f_G$ averages four checks: reasoning closure, the answer marker,
structured box output, and valid normalized coordinates. The final
grounding reward $r_G$ combines mean matched IoU $r_{\mathrm{IoU}}$,
count consistency $r_{\mathrm{cnt}}$, and $f_G$:
\begin{equation}
\begin{aligned}
r_{\mathrm{IoU}}
&=\frac{1}{|G|}\sum_{(p,q)\in\pi^\ast}
\operatorname{IoU}(p,q),\\
r_{\mathrm{cnt}}
&=\frac{\min\{|P|,|G|\}}{\max\{|P|,|G|\}},\\
r_G
&=.72r_{\mathrm{IoU}}+.18r_{\mathrm{cnt}}+.10f_G.
\end{aligned}
\label{eq:grounding_reward}
\end{equation}
Eq.~\eqref{eq:grounding_reward} implements the $0.8/0.2$ IoU--count
and $0.9/0.1$ accuracy--format mixtures; fallback coordinate lists halve
$f_G$.

\begin{table*}[!t]
\centering

\footnotesize
\setlength{\tabcolsep}{1.75pt}
\renewcommand{\arraystretch}{0.87}

\begin{tabular}{
@{}l
*{14}{S[
	  table-format=2.2,
	  table-number-alignment=center,
	  detect-weight=true
	]}
@{}
}
\toprule

\multicolumn{1}{l}{
  \multirow{2}{*}{\textbf{Backbone VLM}}
}
&
\multicolumn{13}{c}{
  \textbf{Disaster Types (Score $\uparrow$)}
}
&
\multicolumn{1}{c}{
  \multirow{2}{*}{\textbf{Avg.}}
}
\\

\cmidrule(lr){2-14}

&
\multicolumn{1}{c}{\textbf{Land.}}
&
\multicolumn{1}{c}{\textbf{Earthq.}}
&
\multicolumn{1}{c}{\textbf{Torn.}}
&
\multicolumn{1}{c}{\textbf{Conf.}}
&
\multicolumn{1}{c}{\textbf{Fire}}
&
\multicolumn{1}{c}{\textbf{Expl.}}
&
\multicolumn{1}{c}{\textbf{Tsun.}}
&
\multicolumn{1}{c}{\textbf{Hurr.}}
&
\multicolumn{1}{c}{\textbf{Volc.}}
&
\multicolumn{1}{c}{\textbf{Flood}}
&
\multicolumn{1}{c}{\textbf{Oil}}
&
\multicolumn{1}{c}{\textbf{Debris}}
&
\multicolumn{1}{c}{\textbf{Bloom}}
& \\
\midrule

\multicolumn{15}{@{}l}{
  \textbf{\textit{Zero-shot Open VLMs (Base Size)}}
} \\

Qwen2.5-VL-7B
& 0.69 & 36.31 & 12.57 & 9.33 & 6.23 & 2.69 & 4.14
& 28.04 & 49.80 & 29.07 & 25.00 & 6.52 & 21.43 & 17.83 \\

LLaVA-OV-7B
& 0.00 & 47.41 & 6.59 & 9.84 & 17.45 & 19.39 & 3.31
& 26.85 & 47.44 & 30.45 & 8.33 & 10.87 & 14.29 & 18.63 \\

MiniCPM-V-8B
& 0.69 & 37.46 & 7.49 & 51.30 & 25.98 & 5.39 & 3.64
& 32.94 & 49.21 & 30.20 & 11.11 & 17.39 & 7.14 & 21.53 \\

InternVL3.5-8B
& 1.39 & 1.59 & 1.05 & 0.00 & 15.12 & 1.26 & 1.49
& 2.15 & 2.17 & 1.38 & 13.89 & 2.17 & 21.43 & 5.01 \\

Qwen3-VL-8B
& 0.69 & 47.55 & 25.15 & 8.81 & 11.30 & 21.01 & 11.92
& 26.49 & 55.51 & 28.57 & 36.11 & 17.39 & 0.00 & 22.35 \\

Gemma-3-12B-it
& 0.00 & 30.84 & 4.34 & 8.29 & 18.50 & 13.64 & 1.16
& 28.04 & 48.82 & 31.20 & 69.44 & 13.04 & 7.14 & 21.11 \\

\midrule

\multicolumn{15}{@{}l}{
  \textbf{\textit{Zero-shot Open VLMs (Large Size)}}
} \\

Ovis2-16B
& 0.00 & 26.08 & 12.72 & 7.25 & 11.54 & 8.26 & 8.28
& 38.66 & 41.54 & 48.75 & 72.22 & 21.74 & 21.43 & 24.50 \\

Mistral-Small-24B
& 0.69 & 41.50 & 8.08 & 11.92 & 19.58 & 8.26 & 5.79
& 24.82 & 48.03 & 26.57 & 25.00 & 28.26 & 57.14 & 23.51 \\

Qwen3-VL-30B-A3B
& 0.69 & 38.33 & 8.83 & 17.10 & 11.30 & 17.77 & 7.12
& 30.19 & 50.59 & 36.59 & 41.67 & 13.04 & 21.43 & 22.67 \\

\midrule

\multicolumn{15}{@{}l}{
  \textbf{\textit{Zero-shot Open VLMs (Extra-Large Size)}}
} \\

Qwen2.5-VL-32B
& 0.69 & 41.50 & 12.57 & 25.91 & 8.93 & 6.46 & 9.93
& 24.58 & 51.18 & 27.32 & 52.78 & 10.87 & 21.43 & 22.63 \\

Qwen3-VL-32B
& 0.69 & 47.55 & 19.46 & 36.79 & 28.27 & 7.90 & 7.95
& 31.15 & 58.46 & 40.73 & 50.00 & 13.04 & 0.00 & 26.31 \\

Qwen2.5-VL-72B
& 0.69 & 44.96 & 22.75 & 9.33 & 11.94 & 5.57 & 11.42
& 26.61 & 50.79 & 28.32 & 52.78 & 13.04 & 0.00 & 21.40 \\

\midrule

\multicolumn{15}{@{}l}{
  \textbf{\textit{In-domain DisasterSAGE-7B Checkpoints}}
} \\

DisasterSAGE-7B
& 0.69 & 36.17 & 10.93 & 8.81 & 5.63 & 2.87 & 6.13
& 26.37 & 50.00 & 28.07 & 41.67 & 30.43 & 7.14 & 19.61 \\

\hspace{0.8em}+ E2A SFT
& 0.69 & 60.09 & 19.01 & 79.27 & 55.81 & 36.80 & 12.75
& 66.11 & 49.02 & 47.49 & 5.56 & 36.96 & 42.86 & 39.42 \\

\hspace{0.8em}+ Grounding RL
& 0.69 & 49.86 & 27.84 & 80.83 & 63.97 & 36.45 & 13.58
& 66.71 & 58.86 & 47.24 & 61.11 & 15.22 & 64.29 & 45.13 \\

\textbf{\hspace{0.8em}+ E2A Action RL}
& \bfseries 40.97
& \bfseries 76.51
& \bfseries 52.25
& \bfseries 83.42
& \bfseries 82.11
& \bfseries 52.42
& \bfseries 30.30
& \bfseries 73.51
& \bfseries 65.55
& \bfseries 72.93
& \bfseries 69.44
& \bfseries 89.13
& \bfseries 92.86
& \bfseries 67.80 \\

\bottomrule
\end{tabular}
\caption{
Macro scores by disaster type on the fixed test split. Zero-shot VLMs
are grouped by model size; DisasterSAGE-7B rows show successive
alignment stages.
}
\label{tab:disaster_type_results}
\end{table*}

\subsubsection{Stage 2: Action RL}
Action RL optimizes one result per task instance. For a scalar quantitative
prediction $\hat y$ and target $y$, the normalized error is
$\epsilon=|\hat y-y|/\max(|y|,1)$. Eq.~\eqref{eq:numerical_value_reward}
defines its tolerance reward $w(\epsilon)$:
\begin{equation}
w(\epsilon)=
\begin{cases}
1, & \epsilon\leq .02,\\
(.50-\epsilon)/.48, & .02<\epsilon<.50,\\
0, & \epsilon\geq .50.
\end{cases}
\label{eq:numerical_value_reward}
\end{equation}
The task type $t$ uses $C$ for categorical, $B$ for binary, $Q$ for
quantitative, and $Q_u$ for unit-bearing quantitative. For categorical
tasks, $c$ is the exact option-identifier match and $\rho\in[0,1]$ is the
normalized SequenceMatcher ratio between predicted and target option
text; only exact option text gives $\rho=1$. For binary tasks, $b$ is the
exact decision match. For unit-bearing quantitative tasks, $\hat u$ and
$u$ are the predicted and target units. With $\mathbf{1}[\cdot]$ denoting
the indicator function, Eq.~\eqref{eq:action_reward} defines
$r_{\mathrm{ans}}(t)$:
\begin{equation}
r_{\mathrm{ans}}(t)=
\begin{cases}
.5c(1+\rho), & t=C,\\
b, & t=B,\\
w(\epsilon), & t=Q,\\
.9w(\epsilon)+.1\times\mathbf{1}[\hat u=u], & t=Q_u.
\end{cases}
\label{eq:action_reward}
\end{equation}
The format score $f_A$ checks reasoning closure, the answer marker, and
answer validity. The total reward combines answer and format credit as
$r_A=.9r_{\mathrm{ans}}+.1f_A$. The denominator floor stabilizes
training for small-magnitude targets, whereas test scoring follows
Eq.~\eqref{eq:test_metric}. Both stages use group-normalized rewards
with Kullback--Leibler regularization.

\begin{figure*}[!t]
    \centering
    \includegraphics[width=0.68\textwidth]
    {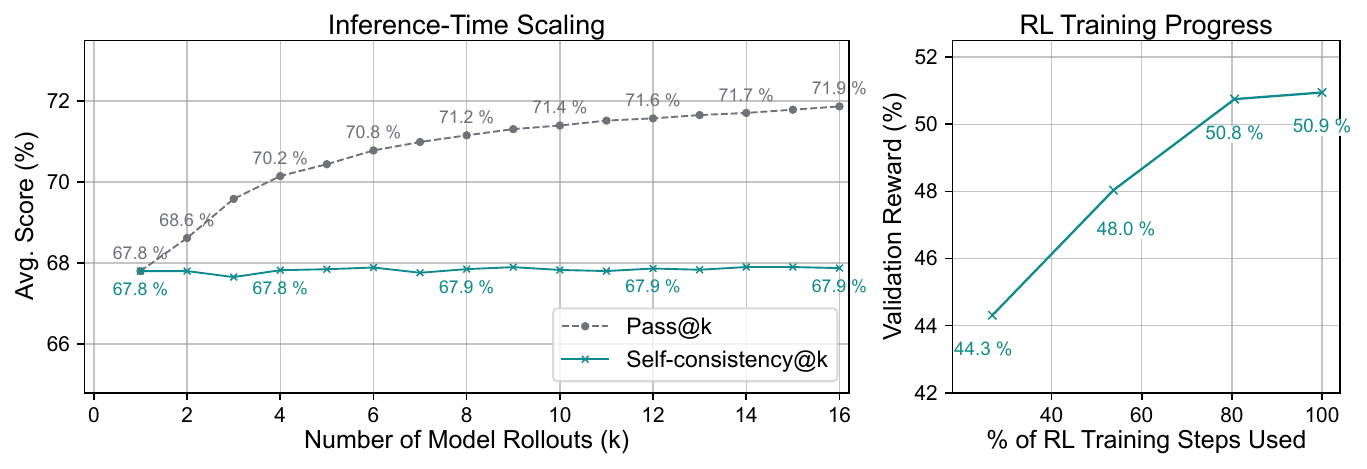}%
    \hspace{0.015\textwidth}%
    \includegraphics[
        width=0.245\textwidth
    ]{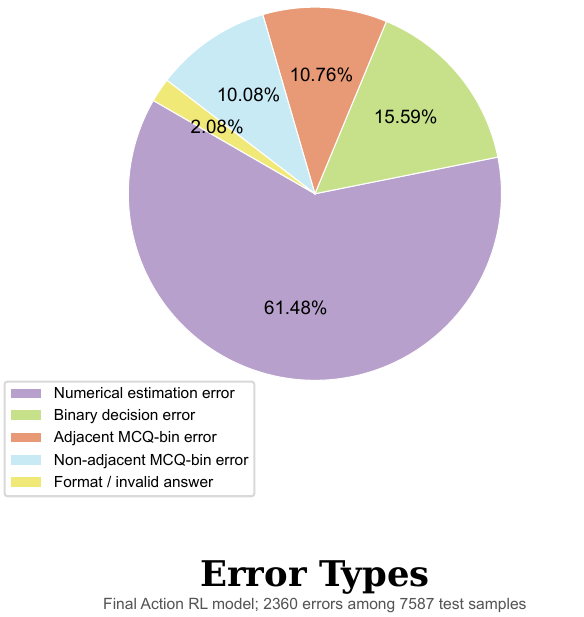}

    \caption{Inference scaling (left), Grounding-RL progress (center), and
residual Action-RL errors (right).}
    \label{fig:scaling_error}
\end{figure*}

\section{Experiments}

\subsection{Experimental Setup}
\label{sec:experimental_setup}

\noindent\textbf{Design.}
We evaluate disaster-level coverage, 5-level stage progression,
matched trace supervision, compute scaling, and residual errors on the
fixed 7,587-sample test set.
The zero-shot pool covers Qwen2.5-VL~\cite{qwen2},
Qwen3-VL~\cite{qwen3}, LLaVA-OneVision~\cite{llava},
and MiniCPM-V~\cite{minicpm}. It also includes
InternVL3.5~\cite{wang2025internvl35}, Gemma~3~\cite{gemma3},
Mistral-Small~\cite{mistralai2025mistral}, and Ovis~\cite{ovis}.
All zero-shot VLMs receive the same inputs and
instructions; every DisasterSAGE-7B
checkpoint uses identical test identifiers.

\noindent\textbf{Metrics.}
Sample $n$ has answer type $t_n$, with $C$ for categorical, $B$ for
binary, $Q$ for quantitative, and $Q_u$ for unit-bearing quantitative.
Categorical and binary outputs are normalized and matched exactly.
For quantitative component $j$, prediction $\hat{y}_{nj}$, target
$y_{nj}$, and component error $\delta_{nj}$ are linked by
$\delta_{nj}=|\hat{y}_{nj}-y_{nj}|$ when $|y_{nj}|<10^{-6}$, and
$\delta_{nj}=|\hat{y}_{nj}-y_{nj}|/|y_{nj}|$ otherwise.
For categorical or binary samples, $\hat{y}_n$ is the normalized
prediction and $y_n$ is the normalized target. For quantitative samples,
$J$ is the number of components; for unit-bearing samples, $\hat{u}_n$
and $u_n$ are canonicalized predicted and target unit strings. The sample
score $\sigma_n$ is
\begin{equation}
\sigma_n=
\begin{cases}
\mathbf{1}[\hat{y}_n=y_n],
& t_n\in\{C,B\},\\
\displaystyle\prod_{j=1}^{J}\mathbf{1}[\delta_{nj}\leq 0.2],
& t_n=Q,\\
\displaystyle\mathbf{1}[\hat{u}_n=u_n]
\prod_{j=1}^{J}\mathbf{1}[\delta_{nj}\leq 0.2],
& t_n=Q_u.
\end{cases}
\label{eq:test_metric}
\end{equation}
Thus near-zero targets use an absolute tolerance of 0.2, whereas others
use a 20\% relative tolerance. All vector components must pass, and
unit-bearing answers must exactly match the target unit. The soft unit
term provides graded training feedback, while evaluation requires exact
agreement. These tolerances are deterministic acceptance rules rather
than estimates of calibration, operational uncertainty, or measurement
precision. Categorical answers are scored by option identifier, with
identifier--text agreement logged separately. For disaster-type and
E2A-level evaluation, we report 100 times the unweighted mean of
group-wise sample averages, preventing frequent groups from dominating.

\noindent\textbf{Implementation.} 
We construct DisasterSAGE-7B by merging Qwen2.5-VL-7B-Instruct~\cite{qwen2}
and Qwen2.5-Coder-7B~\cite{qwencoder} around their shared Qwen2.5-7B
language backbone with $\lambda=0.95$. Only language parameters are
merged; the vision encoder, projector, processor, and visual-token rows
remain from the VLM. SFT uses LLaMA-Factory~\cite{llamafactory} with
rank-16 LoRA ($\alpha=32$, dropout 0.05) on language projections while
vision remains frozen. Three bfloat16 epochs on eight NVIDIA H100 80 GB
GPUs use 8,192-token sequences, AdamW, and a peak learning rate of
$10^{-4}$, taking 11.77 h (94.16 GPU-hours). RL uses EasyR1 on
HybridFlow/veRL~\cite{hybridflow} with FSDP, four rollouts at temperature
1, global batch size 32, learning rate $10^{-6}$, and KL coefficient
$10^{-2}$. On four H100 GPUs, Grounding RL runs 3,722 steps for 99.68 h
(398.70 GPU-hours; maximum 4,096 tokens), whereas Action RL runs 1,895
steps for 31.05 h (124.18 GPU-hours; maximum 1,024 tokens). Total training
cost is 617.04 H100 GPU-hours.

\subsection{Main Results}

\noindent\textbf{Performance across disaster types.}
Table~\ref{tab:disaster_type_results} reports macro scores over
13 categories. Successive E2A SFT and RL raise DisasterSAGE-7B from
19.61 to 67.80, while the strongest zero-shot reference reaches 26.31.
Action RL improves all 13 categories, showing that complete evidence
recovery and rule-constrained action learning transfer across
terrestrial and marine disasters.

\begin{table}[!htbp]
\centering
\small
\setlength{\tabcolsep}{2.0pt}
\renewcommand{\arraystretch}{1.06}

\begin{tabular}{@{}lrrrrrr@{}}
\toprule
\textbf{Model}
& \textbf{L1}
& \textbf{L2}
& \textbf{L3}
& \textbf{L4}
& \textbf{L5}
& \textbf{Avg.} \\
\midrule

DisasterSAGE-7B
& 17.69
& 3.51
& 22.09
& 10.68
& 0.00
& 10.79 \\

\quad + E2A SFT
& 48.97
& 8.63
& 32.52
& 69.15
& 4.00
& 32.65 \\

\quad + Grounding RL
& 56.57
& 8.31
& 33.09
& 69.47
& 40.00
& 41.49 \\

\textbf{\quad + Action RL}
& \textbf{73.65}
& \textbf{67.41}
& \textbf{48.84}
& \textbf{86.14}
& \textbf{56.00}
& \textbf{66.41} \\

\bottomrule
\end{tabular}
\caption{Full-data stage progression across E2A levels.}
\label{tab:stage_self_improvement}
\end{table}

\begin{table}[!htbp]
\centering
\small
\setlength{\tabcolsep}{1.2pt}

\begin{tabularx}{\columnwidth}{@{}>{\raggedright\arraybackslash}Xrrrrrr@{}}
\toprule
\textbf{Supervision Source}
& \textbf{L1}
& \textbf{L2}
& \textbf{L3}
& \textbf{L4}
& \textbf{L5}
& \textbf{Avg.} \\
\midrule

RS-EoT
& 20.65
& 0.32
& 18.77
& 12.03
& 0.00
& 10.35 \\

VLM Distillation
& 42.65
& 22.68
& 31.03
& 60.79
& 48.00
& 41.03 \\

DisasterSAGE E2A
& \textbf{64.01}
& \textbf{26.20}
& \textbf{38.19}
& \textbf{69.74}
& \textbf{48.00}
& \textbf{49.23} \\

\bottomrule
\end{tabularx}
\caption{Matched-2K supervision-source ablation.}
\label{tab:trace_synthesis_sft}
\end{table}

\noindent\textbf{Performance across E2A levels.}
Table~\ref{tab:stage_self_improvement} shows that full-data training
raises the level-macro score from 10.79 to 66.41. SFT mainly improves
L1 and L4, Grounding RL boosts L5, and Action RL improves all levels.
Because each checkpoint inherits its predecessor, the results reflect
a curriculum rather than isolated stage effects. The strong L2 and L5
gains suggest that rule alignment is particularly useful for geometric
reasoning and optimization.

\subsection{Trace, Scaling, and Error Analysis}

\noindent\textbf{Trace supervision.}
Under matched model, data, and optimization settings,
Table~\ref{tab:trace_synthesis_sft} shows that DisasterSAGE E2A achieves
49.23, outperforming VLM distillation at 41.03 and
RS-EoT~\cite{Socrates} at 10.35. Although individual trace fields are
not isolated, the 8.20-point gain over VLM distillation supports
structured E2A supervision over generic rationale transfer.

\noindent\textbf{Compute scaling and residual errors.}
Figure~\ref{fig:scaling_error} shows that larger rollout budgets improve
Pass@$k$ but not self-consistency, indicating that majority voting misses
some correct candidates. Grounding-RL validation reward increases
steadily. Numerical estimation accounts for 61.48\% of residual errors,
with the remainder arising from binary decisions, categorical bins, and
formatting.

\section{Conclusion}
We introduce DisasterSAGE for auditable disaster reasoning from remote sensing imagery. DisasterSAGE-Agent converts complete evidence, expert knowledge, and deterministic execution into verifiable E2A traces, while DisasterSAGE-Bench structures these traces as multi-hazard executable tasks. To support effective learning of E2A reasoning, we further introduce DisasterSAGE-7B, which focuses on evidence recovery and rule-constrained action generation.

\section*{Acknowledgments}
This work was supported by the University Development Fund-Research Start-up Fund
from the Chinese University of Hong Kong, Shenzhen (grant No.~UDF01003964).

\bibliography{aaai2026}

@inproceedings{disasterm3,
  title={DisasterM3: A Remote Sensing Vision-Language Dataset for Disaster Damage Assessment and Response},
  author={Wang, Junjue and Xuan, Weihao and Qi, Heli and Liu, Zhihao and Liu, Kunyi and Wu, Yuhan and Chen, Hongruixuan and Song, Jian and Xia, Junshi and Zheng, Zhuo and Yokoya, Naoto},
  booktitle={Advances in Neural Information Processing Systems, Datasets and Benchmarks Track},
  volume={38},
  year={2025}
}

@article{mados,
  title={Detecting marine pollutants and sea surface features with deep learning in sentinel-2 imagery},
  author={Kikaki, Katerina and Kakogeorgiou, Ioannis and Hoteit, Ibrahim and Karantzalos, Konstantinos},
  journal={ISPRS Journal of Photogrammetry and Remote Sensing},
  volume={210},
  pages={39--54},
  year={2024},
  doi={10.1016/j.isprsjprs.2024.02.017},
  publisher={Elsevier}
}

@inproceedings{Socrates,
  title={Asking like Socrates: Socrates helps VLMs understand remote sensing images},
  author={Shao, Run and Li, Ziyu and Zhang, Zhaoyang and Xu, Linrui and He, Xinran and Yuan, Hongyuan and He, Bolei and Dai, Yongxing and Yan, Yiming and Chen, Yijun and others},
  booktitle={Proceedings of the IEEE/CVF Conference on Computer Vision and Pattern Recognition},
  pages={26465--26475},
  year={2026}
}

@article{satellite,
  title={Satellite remote sensing for disaster management support: A holistic and staged approach based on case studies in Sentinel Asia},
  author={Kaku, Kazuya},
  journal={International Journal of Disaster Risk Reduction},
  volume={33},
  pages={417--432},
  year={2019},
  doi={10.1016/j.ijdrr.2018.09.015},
  publisher={Elsevier}
}

@article{xbd,
  title={xBD: A Dataset for Assessing Building Damage from Satellite Imagery},
  author={Gupta, Ritwik and Hosfelt, Richard and Sajeev, Sandra and Patel, Nirav and Goodman, Bryce and Doshi, Jigar and Heim, Eric and Choset, Howie and Gaston, Matthew},
  journal={arXiv preprint arXiv:1911.09296},
  year={2019},
  url={https://arxiv.org/abs/1911.09296}
}

@article{floodnet,
  title={Floodnet: A high resolution aerial imagery dataset for post flood scene understanding},
  author={Rahnemoonfar, Maryam and Chowdhury, Tashnim and Sarkar, Argho and Varshney, Debvrat and Yari, Masoud and Murphy, Robin Roberson},
  journal={IEEE Access},
  volume={9},
  pages={89644--89654},
  year={2021},
  doi={10.1109/ACCESS.2021.3090981},
  publisher={IEEE}
}

@article{bright,
  title={BRIGHT: A globally distributed multimodal building damage assessment dataset with very-high-resolution for all-weather disaster response},
  author={Chen, Hongruixuan and Song, Jian and Dietrich, Olivier and Broni-Bediako, Clifford and Xuan, Weihao and Wang, Junjue and Shao, Xinlei and Wei, Yimin and Xia, Junshi and Lan, Cuiling and others},
  journal={Earth System Science Data},
  volume={17},
  number={11},
  pages={6217--6253},
  year={2025},
  doi={10.5194/essd-17-6217-2025},
  publisher={Copernicus Publications G{\"o}ttingen, Germany}
}

@article{oil,
  title={Oil spill detection and mapping: A 50-year bibliometric analysis},
  author={Vasconcelos, Rodrigo N and Lima, Andr{\'e} T Cunha and Lentini, Carlos AD and Miranda, Garcia V and Mendon{\c{c}}a, Lu{\'\i}s F and Silva, Marcus A and Cambu{\'\i}, Elaine CB and Lopes, Jos{\'e} M and Porsani, Milton J},
  journal={Remote Sensing},
  volume={12},
  number={21},
  pages={3647},
  year={2020},
  publisher={MDPI}
}

@article{rsvqa,
  title={RSVQA: Visual question answering for remote sensing data},
  author={Lobry, Sylvain and Marcos, Diego and Murray, Jesse and Tuia, Devis},
  journal={IEEE Transactions on Geoscience and Remote Sensing},
  volume={58},
  number={12},
  pages={8555--8566},
  year={2020},
  publisher={IEEE}
}

@inproceedings{earthvqa,
  title={Earthvqa: Towards queryable earth via relational reasoning-based remote sensing visual question answering},
  author={Wang, Junjue and Zheng, Zhuo and Chen, Zihang and Ma, Ailong and Zhong, Yanfei},
  booktitle={Proceedings of the AAAI conference on artificial intelligence},
  volume={38},
  pages={5481--5489},
  year={2024}
}

@article{vrsbench,
  title={Vrsbench: A versatile vision-language benchmark dataset for remote sensing image understanding},
  author={Li, Xiang and Ding, Jian and Elhoseiny, Mohamed},
  journal={Advances in Neural Information Processing Systems},
  volume={37},
  pages={3229--3242},
  year={2024}
}

@inproceedings{geochat,
  title={Geochat: Grounded large vision-language model for remote sensing},
  author={Kuckreja, Kartik and Danish, Muhammad Sohail and Naseer, Muzammal and Das, Abhijit and Khan, Salman and Khan, Fahad Shahbaz},
  booktitle={Proceedings of the IEEE/CVF conference on computer vision and pattern recognition},
  pages={27831--27840},
  year={2024}
}

@article{vision,
  title={Vision-language models in remote sensing: Current progress and future trends},
  author={Li, Xiang and Wen, Congcong and Hu, Yuan and Yuan, Zhenghang and Zhu, Xiao Xiang},
  journal={IEEE Geoscience and Remote Sensing Magazine},
  volume={12},
  number={2},
  pages={32--66},
  year={2024},
  publisher={IEEE}
}

@article{deepseek,
  title={DeepSeek-R1 incentivizes reasoning in LLMs through reinforcement learning},
  author={Guo, Daya and Yang, Dejian and Zhang, Haowei and Song, Junxiao and Wang, Peiyi and Zhu, Qihao and Xu, Runxin and Zhang, Ruoyu and Ma, Shirong and Bi, Xiao and others},
  journal={Nature},
  volume={645},
  number={8081},
  pages={633--638},
  year={2025},
  publisher={Nature Publishing Group UK London}
}

@article{program,
  title={Program of thoughts prompting: Disentangling computation from reasoning for numerical reasoning tasks},
  author={Chen, Wenhu and Ma, Xueguang and Wang, Xinyi and Cohen, William W},
  journal={Transactions on Machine Learning Research},
  year={2023},
  url={https://mlanthology.org/tmlr/2023/chen2023tmlr-program/}
}

@inproceedings{pal,
  title={Pal: Program-aided language models},
  author={Gao, Luyu and Madaan, Aman and Zhou, Shuyan and Alon, Uri and Liu, Pengfei and Yang, Yiming and Callan, Jamie and Neubig, Graham},
  booktitle={International conference on machine learning},
  volume={202},
  pages={10764--10799},
  year={2023},
  organization={PMLR},
  url={https://proceedings.mlr.press/v202/gao23f.html}
}

@inproceedings{viscodex,
  title={Viscodex: Unified multimodal code generation via merging vision and coding models},
  author={Jiang, Lingjie and Huang, Shaohan and Wu, Xun and Li, Yixia and Chen, Guanhua and Zhang, Dongdong and Wei, Furu},
  booktitle={The Fourteenth International Conference on Learning Representations},
  year={2026},
  url={https://openreview.net/forum?id=hUXzPauNEM}
}

@article{remoteclip,
  title={Remoteclip: A vision language foundation model for remote sensing},
  author={Liu, Fan and Chen, Delong and Guan, Zhangqingyun and Zhou, Xiaocong and Zhu, Jiale and Ye, Qiaolin and Fu, Liyong and Zhou, Jun},
  journal={IEEE Transactions on Geoscience and Remote Sensing},
  volume={62},
  pages={1--16},
  year={2024},
  publisher={IEEE}
}

@article{GeoRSCLIP,
  title={RS5M and GeoRSCLIP: A large-scale vision-language dataset and a large vision-language model for remote sensing},
  author={Zhang, Zilun and Zhao, Tiancheng and Guo, Yulong and Yin, Jianwei},
  journal={IEEE Transactions on Geoscience and Remote Sensing},
  volume={62},
  pages={1--23},
  year={2024},
  publisher={IEEE}
}

@article{rsgpt,
  title={Rsgpt: A remote sensing vision language model and benchmark},
  author={Hu, Yuan and Yuan, Jianlong and Wen, Congcong and Lu, Xiaonan and Liu, Yu and Li, Xiang},
  journal={ISPRS Journal of Photogrammetry and Remote Sensing},
  volume={224},
  pages={272--286},
  year={2025},
  publisher={Elsevier}
}

@article{earthgpt,
  title={EarthGPT: A universal multimodal large language model for multisensor image comprehension in remote sensing domain},
  author={Zhang, Wei and Cai, Miaoxin and Zhang, Tong and Zhuang, Yin and Mao, Xuerui},
  journal={IEEE Transactions on Geoscience and Remote Sensing},
  volume={62},
  pages={1--20},
  year={2024},
  publisher={IEEE}
}

@inproceedings{sen1floods11,
  title={Sen1Floods11: A georeferenced dataset to train and test deep learning flood algorithms for sentinel-1},
  author={Bonafilia, Derrick and Tellman, Beth and Anderson, Tyler and Issenberg, Erica},
  booktitle={Proceedings of the IEEE/CVF conference on computer vision and pattern recognition workshops},
  pages={835--845},
  year={2020},
  doi={10.1109/CVPRW50498.2020.00113}
}

@article{rescuenet,
  title={RescueNet: A high resolution UAV semantic segmentation dataset for natural disaster damage assessment},
  author={Rahnemoonfar, Maryam and Chowdhury, Tashnim and Murphy, Robin},
  journal={Scientific data},
  volume={10},
  number={1},
  pages={913},
  year={2023},
  doi={10.1038/s41597-023-02799-4},
  publisher={Nature Publishing Group UK London}
}

@inproceedings{spacenet,
  title={Spacenet 8-the detection of flooded roads and buildings},
  author={H{\"a}nsch, Ronny and Arndt, Jacob and Lunga, Dalton and Gibb, Matthew and Pedelose, Tyler and Boedihardjo, Arnold and Petrie, Desiree and Bacastow, Todd M},
  booktitle={Proceedings of the IEEE/CVF Conference on Computer Vision and Pattern Recognition Workshops},
  pages={1472--1480},
  year={2022}
}

@inproceedings{model,
  title={Model soups: averaging weights of multiple fine-tuned models improves accuracy without increasing inference time},
  author={Wortsman, Mitchell and Ilharco, Gabriel and Gadre, Samir Ya and Roelofs, Rebecca and Gontijo-Lopes, Raphael and Morcos, Ari S and Namkoong, Hongseok and Farhadi, Ali and Carmon, Yair and Kornblith, Simon and others},
  booktitle={International conference on machine learning},
  pages={23965--23998},
  year={2022},
  organization={PMLR}
}

@article{ties,
  title={Ties-merging: Resolving interference when merging models},
  author={Yadav, Prateek and Tam, Derek and Choshen, Leshem and Raffel, Colin A and Bansal, Mohit},
  journal={Advances in neural information processing systems},
  volume={36},
  pages={7093--7115},
  year={2023}
}

@inproceedings{remedy,
  title={Remedy: Recipe merging dynamics in large vision-language models},
  author={Zhu, Didi and Song, Yibing and Shen, Tao and Zhao, Ziyu and Yang, Jinluan and Zhang, Min and Wu, Chao},
  booktitle={The Thirteenth International Conference on Learning Representations},
  year={2025}
}

@article{georeason,
  title={GeoReason: Aligning Thinking And Answering In Remote Sensing Vision-Language Models Via Logical Consistency Reinforcement Learning},
  author={Li, Wenshuai and Xiang, Xiantai and Wen, Zixiao and Zhou, Guangyao and Niu, Ben and Wang, Feng and Huang, Lijia and Wang, Qiantong and Hu, Yuxin},
  journal={arXiv preprint arXiv:2601.04118},
  year={2026}
}

@article{qwen2,
  title={Qwen2.5-VL Technical Report},
  author={Bai, Shuai and Chen, Keqin and Liu, Xuejing and Wang, Jialin and Ge, Wenbin and Song, Sibo and Dang, Kai and Wang, Peng and Wang, Shijie and Tang, Jun and others},
  journal={arXiv preprint arXiv:2502.13923},
  year={2025}
}

@article{llama3,
  title={The Llama 3 Herd of Models},
  author={Dubey, Abhimanyu and Jauhri, Abhinav and Pandey, Abhinav and Kadian, Abhishek and Al-Dahle, Ahmad and Letman, Aiesha and Mathur, Akhil and Schelten, Alan and Yang, Amy and Fan, Angela and others},
  journal={arXiv preprint arXiv:2407.21783},
  year={2024}
}

@misc{skyworkcritic2024,
  title        = {{Skywork Critic Model Series}},
  author       = {Tu, Shiwen and Zhao, Liang and Liu, Chris Yuhao
                  and Zeng, Liang and Liu, Yang},
  year         = {2024},
  month        = sep,
  howpublished = {\url{https://huggingface.co/Skywork}},
  url          = {https://huggingface.co/Skywork}
}

@article{qwencoder,
  title={Qwen2.5-Coder Technical Report},
  author={Hui, Binyuan and Yang, Jian and Cui, Zeyu and Yang, Jiaxi and Liu, Dayiheng and Zhang, Lei and Liu, Tianyu and Zhang, Jiajun and Yu, Bowen and Dang, Kai and others},
  journal={arXiv preprint arXiv:2409.12186},
  year={2024}
}

@inproceedings{llamafactory,
  title={LLaMA-Factory: Unified Efficient Fine-Tuning of 100+ Language Models},
  author={Zheng, Yaowei and Zhang, Richong and Zhang, Junhao and Ye, Yanhan and Luo, Zheyan and Feng, Zhangchi and Ma, Yongqiang},
  booktitle={Proceedings of the 62nd Annual Meeting of the Association for Computational Linguistics: System Demonstrations},
  year={2024}
}

@inproceedings{hybridflow,
  title={HybridFlow: A Flexible and Efficient RLHF Framework},
  author={Sheng, Guangming and Zhang, Chi and Ye, Zilingfeng and Wu, Xibin and Zhang, Wang and Zhang, Ru and Peng, Yanghua and Lin, Haibin and Wu, Chuan},
  booktitle={Proceedings of the Twentieth European Conference on Computer Systems},
  series={EuroSys '25},
  pages={1279--1297},
  publisher={ACM},
  year={2025},
  doi={10.1145/3689031.3696075}
}

@article{deepseekmath,
  title={DeepSeekMath: Pushing the Limits of Mathematical Reasoning in Open Language Models},
  author={Shao, Zhihong and Wang, Peiyi and Zhu, Qihao and Xu, Runxin and Song, Junxiao and Bi, Xiao and Zhang, Haowei and Zhang, Mingchuan and Li, Y. K. and Wu, Y. and Guo, Daya},
  journal={arXiv preprint arXiv:2402.03300},
  year={2024},
  doi={10.48550/arXiv.2402.03300}
}

@article{qwen3,
  title={Qwen3-vl technical report},
  author={Bai, Shuai and Cai, Yuxuan and Chen, Ruizhe and Chen, Keqin and Chen, Xionghui and Cheng, Zesen and Deng, Lianghao and Ding, Wei and Gao, Chang and Ge, Chunjiang and others},
  journal={arXiv preprint arXiv:2511.21631},
  year={2025}
}

@article{gemma3,
  title   = {Gemma 3 Technical Report},
  author  = {{Gemma Team} and Aishwarya Kamath and Johan Ferret and Shreya Pathak and Nino Vieillard and Ramona Merhej and Sarah Perrin and Tatiana Matejovicova and Alexandre Ram{\'e} and Morgane Rivi{\`e}re and Louis Rouillard and Thomas Mesnard and Geoffrey Cideron and Jean-Bastien Grill and Sabela Ramos and Edouard Yvinec and Michelle Casbon and Etienne Pot and Ivo Penchev and others},
  journal = {arXiv preprint arXiv:2503.19786},
  year    = {2025},
  url     = {https://arxiv.org/abs/2503.19786}
}

@article{llava,
  title={Llava-onevision: Easy visual task transfer},
  author={Li, Bo and Zhang, Yuanhan and Guo, Dong and Zhang, Renrui and Li, Feng and Zhang, Hao and Zhang, Kaichen and Zhang, Peiyuan and Li, Yanwei and Liu, Ziwei and others},
  journal={arXiv preprint arXiv:2408.03326},
  year={2024}
}

@article{minicpm,
  title={Minicpm-v: A gpt-4v level mllm on your phone},
  author={Yao, Yuan and Yu, Tianyu and Zhang, Ao and Wang, Chongyi and Cui, Junbo and Zhu, Hongji and Cai, Tianchi and Li, Haoyu and Zhao, Weilin and He, Zhihui and others},
  journal={arXiv preprint arXiv:2408.01800},
  year={2024}
}

@article{wang2025internvl35,
  title   = {{InternVL3.5}: Advancing Open-Source Multimodal Models
             in Versatility, Reasoning, and Efficiency},
  author  = {Wang, Weiyun and Gao, Zhangwei and Gu, Lixin
             and Pu, Hengjun and Cui, Long and Wei, Xingguang
             and Liu, Zhaoyang and Jing, Linglin and Ye, Shenglong
             and Shao, Jie and others},
  journal = {arXiv preprint arXiv:2508.18265},
  year    = {2025}
}

@misc{mistralai2025mistral,
  author       = {{MistralAI}},
  title        = {Mistral 3 Small},
  year         = {2025},
  howpublished = {\url{https://mistral.ai/news/mistral-small-3}},
  note         = {Accessed: 2025-06-17}
}

@article{ovis,
  title={Ovis: Structural embedding alignment for multimodal large language model},
  author={Lu, Shiyin and Li, Yang and Chen, Qing-Guo and Xu, Zhao and Luo, Weihua and Zhang, Kaifu and Ye, Han-Jia},
  journal={arXiv preprint arXiv:2405.20797},
  year={2024}
}

@article{weber2022incidents1m,
  title   = {Incidents1M: A Large-Scale Dataset of Images with Natural Disasters, Damage, and Incidents},
  author  = {Weber, Ethan and Papadopoulos, Dim P. and Lapedriza, Agata and Ofli, Ferda and Imran, Muhammad and Torralba, Antonio},
  journal = {IEEE Transactions on Pattern Analysis and Machine Intelligence},
  volume  = {45},
  number  = {4},
  year    = {2023}
}

@inproceedings{scheele2025ladiv2,
  title     = {LADI v2: Multi-label Dataset and Classifiers for Low-Altitude Disaster Imagery},
  author    = {Scheele, Samuel and Picchione, Katherine and Liu, Jeffrey},
  booktitle = {Proceedings of the IEEE/CVF Conference on Computer Vision and Pattern Recognition Workshops},
  pages     = {2260--2268},
  year      = {2025}
}

@inproceedings{almohannadi2026disastervqa,
  title     = {DisasterVQA: A Visual Question Answering Benchmark Dataset for Disaster Scenes},
  author    = {Al-Mohannadi, Aisha and Firoz, Ayisha and Yang, Yin and Imran, Muhammad and Ofli, Ferda},
  booktitle = {Proceedings of the International AAAI Conference on Web and Social Media},
  volume    = {20},
  pages     = {2711--2722},
  year      = {2026},
  doi       = {10.1609/icwsm.v20i1.42776}
}

@article{tehrani2026disasterinsight,
  title   = {DisasterInsight: A Multimodal Benchmark for Function-Aware and Grounded Disaster Assessment},
  author  = {Tehrani, Sara and Xu, Yonghao and Haglund, Leif and Berg, Amanda and Felsberg, Michael},
  journal = {arXiv preprint arXiv:2601.18493},
  year    = {2026},
  url     = {https://arxiv.org/abs/2601.18493}
}

@article{liu2025rescueadi,
  title   = {RescueADI: Adaptive Disaster Interpretation in Remote Sensing Images With Autonomous Agents},
  author  = {Liu, Zhuoran and Zhao, Danpei and Yuan, Bo and Jiang, Zhiguo},
  journal = {IEEE Transactions on Geoscience and Remote Sensing},
  volume  = {63},
  pages   = {1--14},
  year    = {2025},
  doi     = {10.1109/TGRS.2025.3532594}
}

@article{nicoletta2023firelossrate,
  title   = {{FireLossRate}: An {R} Package to Estimate the Loss Rate of Residential Structures Affected by Wildfires at the Wildland Urban Interface},
  author  = {Nicoletta, Vittorio and Chavard{\`e}s, Rapha{\"e}l D. and Abo El Ezz, Ahmad and Cotton-Gagnon, Anne and B{\'e}langer, Val{\'e}rie and Boucher, Jonathan},
  journal = {MethodsX},
  volume  = {10},
  pages   = {102238},
  year    = {2023},
  doi     = {10.1016/j.mex.2023.102238}
}

@article{arango2023dynamic,
  title   = {Dynamic Thresholds for the Resilience Assessment of Road Traffic Networks to Wildfires},
  author  = {Arango, Erica and Nogal, Maria and Yang, Ming and Sousa, H{\'e}lder S. and Stewart, Mark G. and Matos, Jos{\'e} C.},
  journal = {Reliability Engineering \& System Safety},
  volume  = {238},
  pages   = {109407},
  year    = {2023},
  doi     = {10.1016/j.ress.2023.109407}
}

@article{arango2025recovery,
  title   = {Resilience Assessment in Post-Wildfire Recovery of Road Transport Networks by Dynamic Thresholds and Characteristic Curves},
  author  = {Arango, Erica and Nogal, Maria and Yang, Ming and Sousa, H{\'e}lder S. and Matos, Jos{\'e} C. and Stewart, Mark G.},
  journal = {Reliability Engineering \& System Safety},
  volume  = {264},
  pages   = {111365},
  year    = {2025},
  doi     = {10.1016/j.ress.2025.111365}
}

@article{sayarshad2020dynamic,
  title   = {Dynamic Post-Disaster Debris Clearance Problem with Re-Positioning of Clearance Equipment Items under Partially Observable Information},
  author  = {Sayarshad, Hamid R. and Du, Xinpi and Gao, H. Oliver},
  journal = {Transportation Research Part B: Methodological},
  volume  = {138},
  pages   = {352--372},
  year    = {2020},
  doi     = {10.1016/j.trb.2020.05.011}
}

\end{document}